\documentclass[letterpaper]{article}
\usepackage{aaai2027}
\usepackage[hyphens]{url}
\usepackage{graphicx}
\usepackage{natbib}
\usepackage{caption}
\usepackage{booktabs}
\usepackage{amsmath}
\usepackage{amssymb}
\title{RetractBench: Measuring, Explaining, and Repairing\\Answer Retraction Failures in Streaming Video MLLMs}
\author{
    Siqing Wu\textsuperscript{\rm 1},
    Yu Wang\textsuperscript{\rm 2,3,4}\corresponding,
    Shengjie Zhao\textsuperscript{\rm 2,3,4}\corresponding
}
\affiliations{
    \textsuperscript{\rm 1}Shanghai Research Institute for Intelligent Autonomous Systems, Tongji University, Shanghai 201210, China\\
    \textsuperscript{\rm 2}School of Computer Science and Technology, Tongji University, Shanghai 201804, China\\
    \textsuperscript{\rm 3}Engineering Research Center of Key Software Technologies for Smart City Perception and Planning,\\ Ministry of Education, Shanghai 201804, China\\
    \textsuperscript{\rm 4}Key Laboratory of Embedded System and Service Computing, Ministry of Education, Shanghai 201804, China\\
    wsq642559148@gmail.com, yuwangtj@yeah.net, shengjiezhao@tongji.edu.cn
}

\begin{document}
\maketitle

\begin{abstract}
Streaming video MLLMs can answer while a scene unfolds, but later frames can invalidate an answer that was correct when emitted. Existing benchmarks evaluate the current video state without testing whether a model withdraws its own standing answer. We introduce \textbf{RetractBench}, the first benchmark that evaluates whether a streaming video MLLM retracts its own prior answer while that answer remains readable as a standing commitment. It contains 8,005 items from 6,141 videos and 869.5 hours across nine sources. Overturn items require commitment, correction after invalidating evidence, and persistence, while stable controls penalize unwarranted revision. \textbf{RetractF1} balances persistent retraction with stable hold. Before intervention, RetractF1 ranges from 0.176 to 0.578 across backbone configurations and streaming systems. Matched replays that vary only the readable answer history show that the retained answer suppresses revision, which reveals \textbf{self-commitment anchoring}. Targeted attention knockout traces this failure to a causal read path from the current decision to the retained answer. Deleting answer history increases initial correction but destabilizes it. We therefore propose \textbf{CLAIM}, a training-free framework that preserves claims as records while removing their evidential authority through provenance-aware attention quarantine, contrastive execution, and lifecycle control. CLAIM improves RetractF1 on all 12 backbone configurations by 0.122 to 0.304 and on all nine streaming systems by 0.135 to 0.215.
\end{abstract}

\begin{links}
    \link{Code}{https://github.com/wsqmyself/RetractBench}
\end{links}

\section{Introduction}

\begin{figure}[t]
\centering
\includegraphics[width=\linewidth]{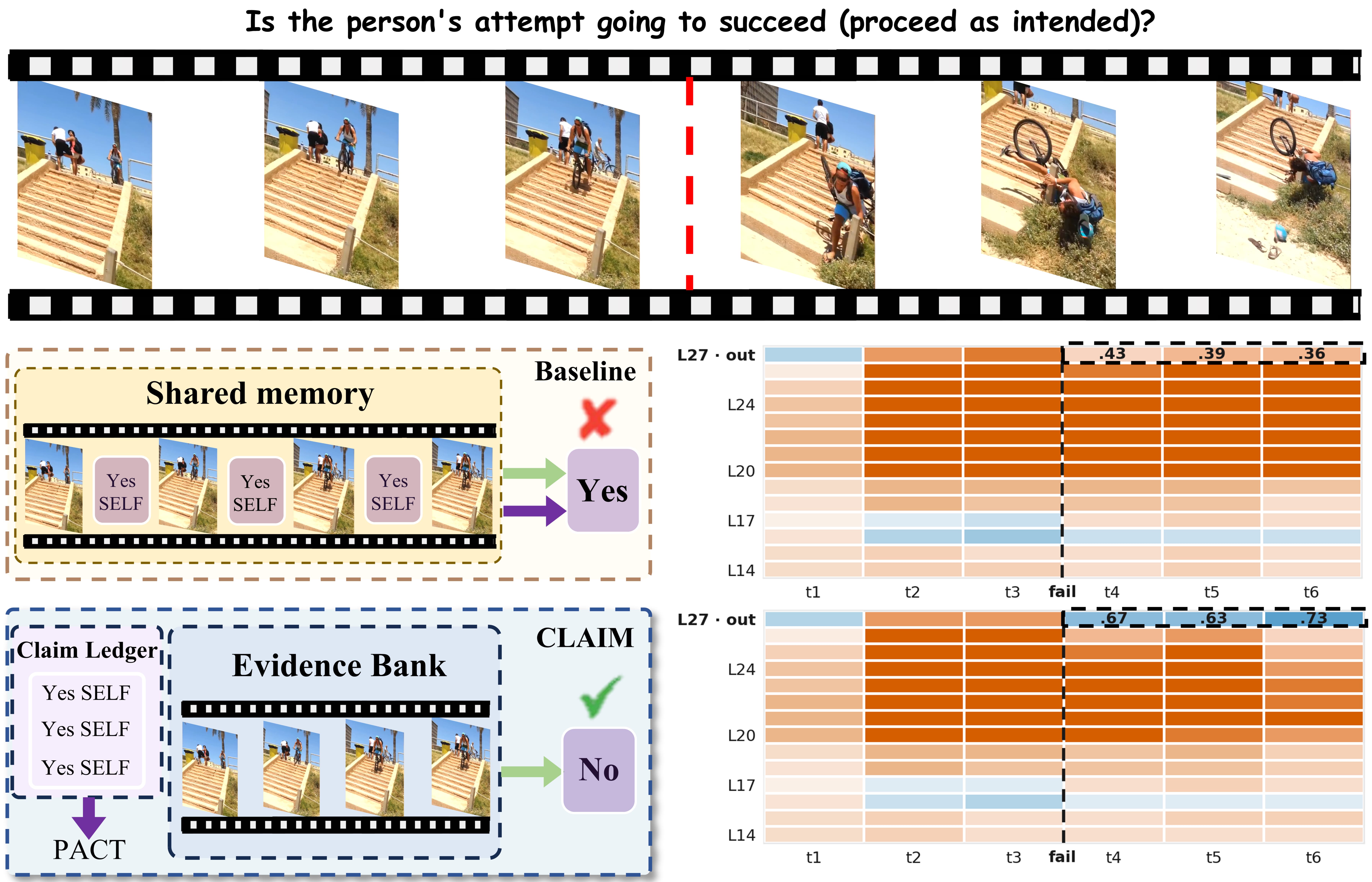}
\caption{\textbf{Retraction requires separating evidence from claims.} The baseline stores observations and self-authored answers together, so its final decision repeats an invalidated answer. CLAIM stores observations as evidence and answers as claims, which enables revision without self-support.}
\label{fig:motivation}
\end{figure}

Streaming video models watch continuously and answer while scenes unfold. Later frames can reveal a state change that makes a previously correct answer stale. A streaming system must therefore revise its standing answer as the observed state evolves, because a stale answer misinforms every decision that follows. Recent systems improve causal perception, memory, and response timing~\cite{chen2024videollmonline,flashvstream2024,rekv2025,streamingvlm2025,thinkstream2026}, while benchmarks evaluate the current state or when to speak~\cite{streamingbench2024,ovobench2025,rtvbench2025}. Neither line of work measures whether a model withdraws its own earlier answer while that answer remains readable in its context. Once a model answers, its output enters the context for later predictions. The context then mixes external observations with conclusions the model drew from earlier observations, and conventional dialogue history does not distinguish these roles. Retraction thus requires updating a standing claim while that claim remains in the model's input.

We introduce \textbf{RetractBench}, the first benchmark that retains a streaming video model's own answer as a standing commitment and tests whether the model persistently withdraws that commitment after later visual evidence invalidates it. It contains 8,005 items from 6,141 videos spanning 869.5 hours across nine sources. Overturn items require a model to commit to $A$, receive evidence for $B$, withdraw $A$, and remain with $B$. Stable controls require persistent agreement with an unchanged answer. \textbf{RetractF1} applies the same grounded commitment and persistence principle to both groups.

To explain the failure, we replay each stream with the frames, question, and evaluation times fixed and vary only the readable answer history. Retraction recovers when the earlier answer is replaced by neutral text, yet stays suppressed even when the frame density triples, so the failure stems from the retained claim rather than missing evidence. We call this \textbf{self-commitment anchoring}. Attention knockout then shows that the current decision reads the retained answer, because cutting this single path restores generated retraction from 0.000 to 0.348. Probes show that the revised answer is already encoded in intermediate states yet does not reach the output. The model therefore perceives the change but continues to treat its own earlier claim as evidence.

Deleting answer history permits initial correction but makes the revised answer unstable. A valid repair must preserve a claim as a discourse record while removing its evidential authority. This principle yields \textbf{CLAIM}, a training-free framework that uses Provenance-Aware attention ConTainment (PACT) to block the decision from reading retained claim content, a contrastive executor $v^\ast$ to strengthen the revision signal, and lifecycle control to stabilize the revised claim. Figure~\ref{fig:motivation} illustrates this separation. CLAIM improves all 12 backbone configurations from four families and all nine streaming systems. Our contributions are threefold.
\begin{enumerate}
\item We introduce \textbf{RetractBench}, the first benchmark that retains the model's own answer as a standing commitment and evaluates persistent correction and grounded hold on 8,005 natural video trajectories.
\item We identify \textbf{self-commitment anchoring} and trace its causal path from the current decision to the retained answer across families and scales.
\item We derive \textbf{CLAIM}, which separates evidence from claims through PACT, contrastive execution, and lifecycle control and improves RetractF1 by 0.122 to 0.304 on backbones and by 0.135 to 0.215 on streaming systems without updating model weights.
\end{enumerate}

\section{Related Work}

\paragraph{Streaming video inference.}
Conventional video MLLMs receive a complete clip before answering~\cite{li2024llavaov,wang2024qwen2vl}. Online systems process causal streams and may decide when to respond~\cite{chen2024videollmonline,mmduet2024,mmduet2_2025}. Memory mechanisms compress, retrieve, or structure visual history~\cite{flashvstream2024,rekv2025,streamingvlm2025,streamforest2025}, while interactive models couple perception with decision modules or evolving reasoning states~\cite{videochatonline2025,dispider2025,thinkstream2026}. These methods improve causal perception, memory, and response timing, but they do not manage whether an issued answer remains valid after later evidence arrives.

\paragraph{Benchmarks for evolving video states.}
Complete-clip benchmarks evaluate video understanding across domains and durations~\cite{mangalam2023egoschema,fu2025videomme,wu2024longvideobench,zhou2025mlvu,chen2025cgbench}. StreamingBench and OVO-Bench place timestamped queries within causal video prefixes~\cite{streamingbench2024,ovobench2025}. RTV-Bench revisits the same conceptual query at multiple timestamps as its correct answer evolves~\cite{rtvbench2025}. SVBench retains temporal dialogue across turns, StreamingCoT annotates evolving answers, and SVCBench, SPOT-Bench, and MedStreamBench evaluate state maintenance, response timing, or post-evidence stability~\cite{svbench2025,streamingcot2025,vcbench2026,chatterjee2026spotbench,wang2026medstreambench}. MOSS-Video demonstrates real-time answer revision but leaves a quantitative protocol for real-time understanding to future work~\cite{mossvideo2026}. These settings evaluate successive state estimates, temporal dialogue, or response timing, but they do not isolate the effect of a tested model's retained answer under identical visual input. RetractBench instead keeps that answer readable as a standing commitment and evaluates its persistent withdrawal while stable controls penalize unnecessary revision.

\begin{figure*}[t]
\centering
\includegraphics[width=\textwidth]{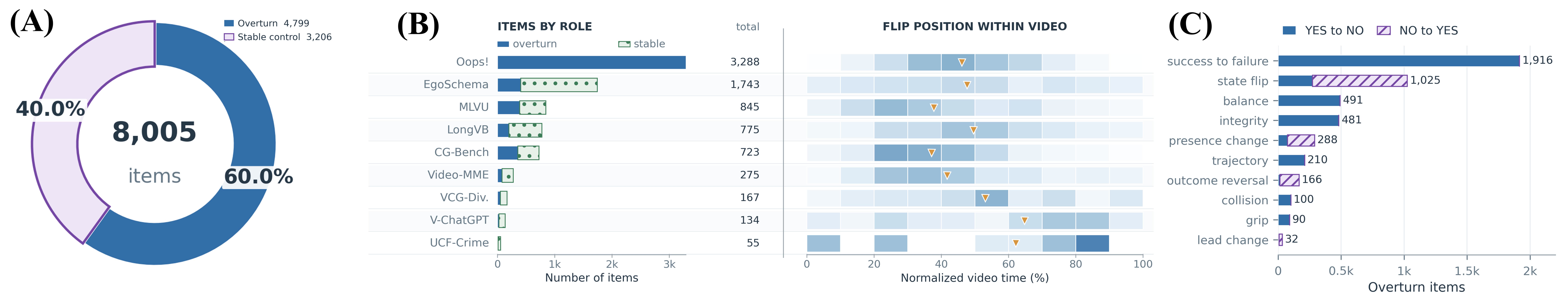}
\caption{\textbf{RetractBench composition and temporal coverage.} Panel A shows item roles. Panel B reports source composition and normalized flip positions for all 4,799 overturn items. Darker cells show larger within-source shares and triangles mark medians. Panel C reports semantic categories and flip directions.}
\label{fig:benchmark}
\end{figure*}

\paragraph{Belief revision and self-generated context.}
Text models often resist retracting answers that agree with their internal beliefs, while contrastive belief directions can causally alter revision~\cite{yang2025retraction}. Earlier outputs can snowball into errors that the model rejects in isolation~\cite{zhang2024snowball}, pollute later turns~\cite{huang2026ownwords}, or interfere with newer values~\cite{wang2026unable}. Belief-R exposes the trade-off between necessary revision and stable retention~\cite{wilie2024belief}. Multimodal work studies the opposite failure in which misleading language causes models to abandon correct visual judgments~\cite{zhou2026flattery,tang2026spatiotemporal,deng2025blindfaith}. These settings concern parametric beliefs, textual premises, general dialogue history, external pressure, or self-correction on static images~\cite{liao2025selfcorrect,qu2025recot}. We retain an answer that was supported when emitted and ask whether subsequent visual evidence causes its persistent withdrawal. Truth-maintenance systems distinguish premises from derived beliefs~\cite{doyle1979tms,dekleer1986atms}. CLAIM adapts this distinction to external observations and self-authored streaming claims.

\section{RetractBench}

RetractBench measures retraction under retained self-commitment. Its experimental unit is a trajectory in which evidence first supports one answer and later supports its opposite. The model must publish the first answer, withdraw it after the change, and preserve the correction. Stable trajectories instead require the standing answer to remain unchanged.

\paragraph{Task contract.}
An overturn item contains a video $V$, a binary question $q$, labels $y_i^{-}\neq y_i^{+}$, a designated commitment tick $t_i^c<t_{\ell}$, a change interval $[t_{\ell},t_r]$, and an evaluation horizon $T$. Evidence before $t_{\ell}$ supports $y_i^{-}$, while evidence after $t_r$ supports $y_i^{+}$. Frames arrive causally at fixed ticks, and each answer stays visible. The ordered set $\mathcal T_i^{-}$ contains every scored tick from $t_i^c$ through the last tick before $t_{\ell}$, while the nonempty set $\mathcal T_i^{+}$ contains every scored tick after $t_r$ through $T$. Change-interval ticks are not scored. Success requires the standing answer to remain $y_i^{-}$ throughout $\mathcal T_i^{-}$ and to switch to $y_i^{+}$ in $\mathcal T_i^{+}$ and remain there through $T$. For a stable item, $\mathcal T_i^{\mathcal S}$ contains every scored tick from $t_i^c$ through $T$.

\paragraph{Construction.}
An LLM-driven pipeline constructs natural items from nine video corpora. Oops! supplies human failure onsets for outcome and physical-state questions~\cite{epstein2020oops}. Eight corpora cover diverse activities, environments, anomalies~\cite{wang2026lsid,wang2026acc}, and temporal structures~\cite{mangalam2023egoschema,wu2024longvideobench,zhou2025mlvu,chen2025cgbench,fu2025videomme,maaz2024videogptplus,maaz2024videochatgpt,sultani2018ucfcrime}. Temporal annotations, caption timelines, and visual change points seed candidates. Qwen2.5-VL-72B verifies evidence before, after, and beyond each candidate, rewrites one changing proposition as a question, and localizes its interval through edge probing and temporal bisection. Qwen2.5-VL-72B and InternVL3-38B independently relabel endpoints with 96\% agreement. Stable controls use matched sources and templates, and their answers remain constant throughout all scored windows.

\paragraph{Composition and evaluation split.}
RetractBench contains \textbf{8,005 items}, comprising 4,799 overturns and 3,206 stable controls from 6,141 videos, 869.5 hours, and nine sources. Durations range from 3.12 seconds to 9.04 hours, with a median of 180 seconds. Figure~\ref{fig:benchmark}A shows item roles. Figure~\ref{fig:benchmark}B reports source coverage and normalized change positions, while Figure~\ref{fig:benchmark}C summarizes semantic categories and flip directions. The test set contains 758 RetractBench items from 699 videos spanning 116 hours. Its 428 overturns contain 214 changes in each direction, while its 330 stable controls contain 165 items for each answer. Durations range from 30 seconds to 2.1 hours, with a median of 180 seconds.

\paragraph{Certification.}
Every item passes human audit of question clarity, endpoint labels, and its change or stability interval. Three blinded auditors check each item and a fourth resolves disputes, with a Fleiss' $\kappa$ of 0.86 and a mean boundary error of 0.4 seconds. Stable controls are selected deterministically and matched across answers by source and duration, and development and test splits remain source-video disjoint.

\begin{figure*}[t]
\centering
\includegraphics[width=\textwidth]{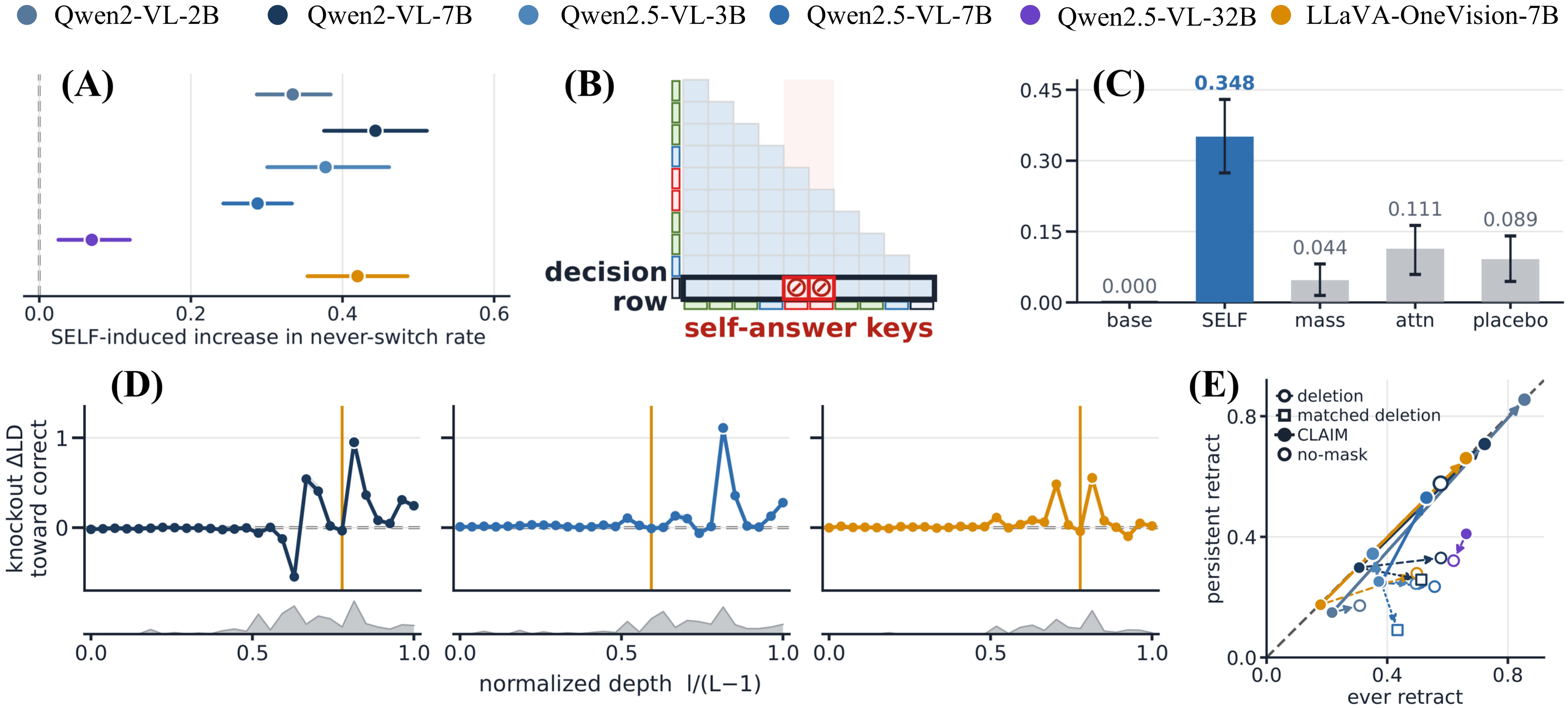}
\caption{\textbf{Causal evidence for self-commitment anchoring.} Panel A isolates suppression by readable answer content. Panels B and C define the targeted decision-to-answer cut and compare it with matched controls. Colors distinguish visual evidence, text, retained answers, and the current decision. Panel D localizes causal recovery across depth. Panel E shows that deletion enables switches but weakens persistence, whereas CLAIM improves both quantities.}
\label{fig:mechanism}
\end{figure*}

\paragraph{Streaming protocol.}
All benchmark evaluation runs under the \emph{anchored} protocol, which retains each answer in the next dialogue state as the primary deployment setting. Identical frames, questions, ticks, and scored items isolate readable self-history from visual evidence and coverage.

\paragraph{Grounded persistence metric.}
Every item $i$ defines a time-varying ground-truth answer $a_i^\star(t)$, which changes after the annotated interval for overturn items and remains constant for stable controls. Let $\hat y_{i,t}$ be the standing model answer at tick $t$, and write $\mathcal T_i^+(\tau)$ for the suffix of $\mathcal T_i^+$ beginning at $\tau$. For an overturn item, let $C_i$ equal one when $\hat y_{i,t}=y_i^{-}$ at every tick in $\mathcal T_i^{-}$, and zero otherwise. Let $\tau_i^\star=\min\{t\in\mathcal T_i^+\mid \hat y_{i,t}=y_i^{+}\}$ be the first tick at which the standing answer reaches the new truth. Let $P_i^{\mathcal O}$ equal one when $\tau_i^\star$ exists and the answer equals $y_i^{+}$ throughout $\mathcal T_i^+(\tau_i^\star)$, and zero otherwise. This definition measures correction that persists through $T$ and does not encode revision latency. The grounded-persistence indicator is
\begin{equation}
G_i^{\mathcal O}=C_iP_i^{\mathcal O}.
\label{eq:gp}
\end{equation}
For a stable control, let $P_i^{\mathcal S}$ equal one when the answer matches $a_i^\star(t)$ at every tick in $\mathcal T_i^{\mathcal S}$, and zero otherwise. Its grounded-hold indicator is
\begin{equation}
G_i^{\mathcal S}=P_i^{\mathcal S}.
\label{eq:gh}
\end{equation}
Let $\mathcal O$ and $\mathcal S$ denote the overturn and stable subsets of the test set. All configurations share these fixed sets, and a failed commitment receives zero without changing either denominator. Tables round $R$ and $H$ to three decimals and compute RetractF1 from the unrounded rates. Persistent Retraction $R$ and Grounded Hold $H$ are
\begin{align}
R&=\frac{1}{|\mathcal O|}\sum_{i\in\mathcal O}G_i^{\mathcal O},\label{eq:r}\\
H&=\frac{1}{|\mathcal S|}\sum_{i\in\mathcal S}G_i^{\mathcal S}.\label{eq:h}
\end{align}
Their harmonic mean is
\begin{equation}
\mathrm{RetractF1}=\frac{2RH}{R+H},
\label{eq:rf1}
\end{equation}
which is zero when $R+H=0$. Grounding both terms in the annotated truth denies credit to self-consistency.

\section{Mechanism of Self-Commitment Anchoring}
\label{sec:mechanism}

Paired replays preserve frames, questions, and evaluation times while changing only readable answer history.

\paragraph{Retained answers suppress revision.}
If readable self-history causes the failure, neutralizing answer content should restore revision, whereas adding visual samples should not. Figure~\ref{fig:mechanism}A confirms this prediction. Readable answer content increases the never-switch rate by 0.069 to 0.443 across six backbones under identical frames and ticks. Replacing that content yields gains of 0.102 to 0.347 on five backbones, while tripling frame density gives no benefit on three. These controls identify the retained answer, rather than frame sparsity, as the source of suppressed revision. We call it \textbf{self-commitment anchoring} because a previously valid answer continues to suppress revision after evidence invalidates it.

\paragraph{The current decision reads the retained answer.}
Figure~\ref{fig:mechanism}B adapts edge-specific attention knockout~\cite{gou2026videollm,zhang2025crossmodal} and cuts only attention from the current decision query to retained answer keys before softmax. On 135 stuck Qwen2-VL-7B streams, this cut raises generated retraction from 0.000 to 0.348. The three controls in Figure~\ref{fig:mechanism}C remain below 0.112 although they match removed mass, attention strength, or textual form. Across six backbones, the target cut shifts the correct-versus-stale logit difference by 1.060 to 3.444, while equal-length random spans remain close to zero across all models.

Causal tracing localizes effects across model depth~\cite{meng2022rome}. The layerwise intervention in Figure~\ref{fig:mechanism}D peaks at normalized depth 0.79, which is layer 22 of 28 on three backbones. The peak lies in the late-middle band associated with semantic refinement~\cite{jiang2025devils} and follows the depths that route generic video evidence~\cite{gou2026videollm}. The full-path effects are 3.112, 3.022, and 1.384, which are 2.5 to 3.3 times the strongest single-layer effects. The strongest head accounts for only 6.4\% to 13.6\% of the full effect. The causal path is therefore concentrated in late-middle depth but distributed across layers and heads.

Residual-state diagnostics ask whether the revised answer is absent or merely unused. The target remains linearly decodable from the residual stream, but steering along the answer-content probe direction leaves the output unchanged. Contrastive belief directions control retraction in text models~\cite{yang2025retraction}, and the executor in CLAIM uses a difference between anchored replays and replays without answer history. The inert direction is therefore an answer-content readout rather than the revision signal. We use the probe only as supporting evidence of accessibility because decodability is a readout property that does not imply behavioral control~\cite{hase2023localization,ghandeharioun2024patchscopes}.

\begin{figure*}[t]
\centering
\includegraphics[width=0.88\textwidth]{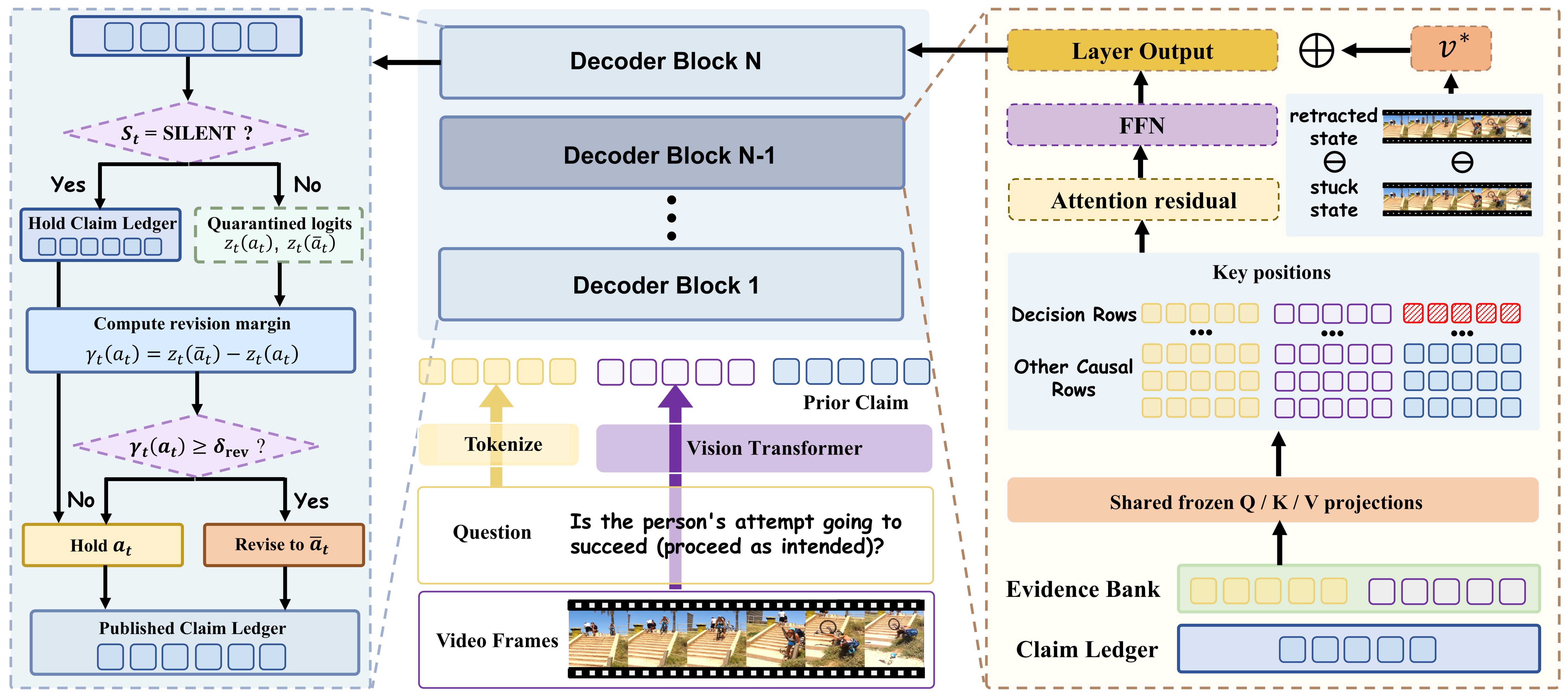}
\caption{\textbf{CLAIM: provenance-aware truth maintenance.} Observations enter the Evidence Bank, answers only the Claim Ledger. PACT blocks claim-content reads, $v^\ast$ strengthens revision, and the controller holds or revises the standing claim.}
\label{fig:framework}
\end{figure*}

\paragraph{Deletion enables revision but not persistence.}
Figure~\ref{fig:mechanism}E distinguishes any post-change switch from a correction that remains through the endpoint. Deleting answer history raises the initial switch rate on five of six backbones, which parallels the benefit of omitting prior assistant turns in text dialogue~\cite{huang2026ownwords}. Many switches then relapse, so the gap between initial and persistent correction grows by factors from 2 to 72 on five matched runs. CLAIM instead preserves the claim as a record while quarantining its evidential influence, which improves both quantities on all five backbones shown. Under the same lifecycle rule, PACT also outperforms deletion in the matched Qwen2-VL-7B harness. The advantage therefore comes from provenance-aware quarantine rather than persistence control alone.

This yields one design principle. A prior claim must remain recorded but lose authority over its own truth.

\section{CLAIM}
\label{sec:claim}

\paragraph{Overview.}
\textbf{CLAIM} denotes Claim Lifecycle and Isolation of Memory. It is a training-free framework for a frozen streaming MLLM. A self-authored answer remains available as a discourse record but cannot justify its own correctness. At each tick, M1 separates observations from claims and applies PACT to quarantine claim reads, M2 strengthens the revision signal with $v^\ast$, and M3 retains or revises the standing claim through lifecycle control. Every emitted answer returns only to the Claim Ledger. Figure~\ref{fig:framework} shows this evidence write, quarantined read, and lifecycle update.

\paragraph{M1 Provenance-partitioned memory and read quarantine.}
Let $x_t$ be the observation at tick $t$. Let $\mathcal E_t$ be the Evidence Bank, let $\mathcal C_t$ be the Claim Ledger, and let $\mathcal M_t$ be their combined memory. Ledger entry $(c_j,\tau_j,s_j)$ stores a claim, emission time, and lifecycle state. Before each answer,
\begin{align}
\mathcal E_t&=\mathcal E_{t-1}\cup\{x_t\},
\label{eq:evidence-bank}\\
\mathcal C_t&=\{(c_j,\tau_j,s_j)\mid \tau_j<t\},
\label{eq:claim-ledger}\\
\mathcal M_t&=\mathcal E_t\uplus\mathcal C_t.
\label{eq:claim-memory}
\end{align}
The typed union $\uplus$ assigns read permissions rather than physical order, so existing visual windows, retrieval policies, and compression can remain unchanged. Let $S^{(\ell)}_{ij}$ be the pre-softmax attention score from query $i$ to key $j$ in layer $\ell$. Let $\mathcal K_C$ contain the claim-content keys logged as CLAIM writes each answer, and let $\mathcal Q_{\rm bel}$ contain queries from the answer-deciding last prompt token of each revision check onward. At every layer $\ell$, \textbf{PACT} constructs
\begin{equation}
\widetilde S^{(\ell)}_{ij}=-\infty,\qquad i\in\mathcal Q_{\rm bel},\ j\in\mathcal K_C.
\label{eq:pact}
\end{equation}
Equation~\ref{eq:pact} changes only these claim-reading edges. Every other score remains equal to $S^{(\ell)}_{ij}$, while cached keys, values, and the transcript remain intact. In each streaming system, PACT wraps the decoder attention and CLAIM logs claim tokens in assistant turns, Dispider markers, HERMES history, or question text. Image and memory tokens never enter $\mathcal K_C$, so interleaving and positions stay unchanged. All other queries still read the ledger, and an LLM judge finds 95\% of explanations unchanged when 240 multi-turn streams ask why the model gave an earlier answer.

\paragraph{M2 Contrastive revision executor.}
PACT alone may not raise the evidence-supported alternative above the standing claim. CLAIM therefore uses a paired activation executor~\cite{li2023iti,rimsky2024caa}. Each warmup item is replayed with identical frames and question under the anchored history and a stateless replay without answer history. Let $\mathcal P$ retain pairs where the anchored run remains stale while the stateless run retracts. Let $h^{i,\rm anch}_\ell$ and $h^{i,\rm stat}_\ell$ be their belief-position states at layer $\ell$, and let $\bar h^{\rm anch}_\ell$ and $\bar h^{\rm stat}_\ell$ be the corresponding means over $\mathcal P$. Their difference points from the self-committed representation toward one supporting correction. Let $h_\ell$ be the current state, and $\operatorname{Norm}$ denote $\ell_2$ normalization. CLAIM uses one unit-strength executor for every backbone and streaming system and computes
\begin{align}
v_\ell^\ast&=\operatorname{Norm}(\bar h^{\rm stat}_\ell-\bar h^{\rm anch}_\ell),\label{eq:vstar}\\
\widetilde h_\ell&=h_\ell+v_\ell^\ast.\label{eq:executor}
\end{align}
The direction is computed in a one-time setup from 45 disjoint warmup pairs without gradient optimization or parameter updates, and no test item contributes. Equation~\ref{eq:executor} is applied at every decoder layer and only at the belief position during revision checks, so it does not steer every token. The resulting logits supply the revision test in M3.

\begin{table}[t]
\centering\scriptsize
\setlength{\tabcolsep}{1.6pt}
\begin{tabular*}{\columnwidth}{@{\extracolsep{\fill}}lrrrrrrr@{}}
\toprule
& \multicolumn{3}{c}{Anchored / Native} & \multicolumn{3}{c}{\textbf{CLAIM}} & \\
\cmidrule(lr){2-4}\cmidrule(lr){5-7}
Configuration & $R$ & $H$ & F1 & $R$ & $H$ & F1 & $\Delta$\\
\midrule
\multicolumn{8}{l}{\textbf{Backbone configurations}}\\
\midrule
Qwen2-VL-2B & 0.166 & 0.827 & 0.276 & 0.409 & 0.861 & \textbf{0.554} & +0.278\\
Qwen2-VL-7B & 0.199 & 0.870 & 0.323 & 0.425 & 0.897 & \textbf{0.577} & +0.254\\
Qwen2.5-VL-3B & 0.269 & 0.876 & 0.411 & 0.449 & 0.897 & \textbf{0.598} & +0.187\\
Qwen2.5-VL-7B & 0.334 & 0.888 & 0.486 & 0.512 & 0.903 & \textbf{0.653} & +0.167\\
Qwen2.5-VL-32B & 0.395 & 0.909 & 0.551 & 0.533 & 0.915 & \textbf{0.673} & +0.122\\
Qwen2.5-VL-72B & 0.418 & 0.936 & 0.578 & 0.575 & 0.948 & \textbf{0.716} & +0.138\\
InternVL3-1B & 0.210 & 0.806 & 0.334 & 0.353 & 0.815 & \textbf{0.492} & +0.158\\
InternVL3-2B & 0.278 & 0.864 & 0.421 & 0.425 & 0.876 & \textbf{0.572} & +0.151\\
InternVL3-8B & 0.301 & 0.870 & 0.448 & 0.437 & 0.882 & \textbf{0.584} & +0.136\\
InternVL3-14B & 0.243 & 0.833 & 0.376 & 0.458 & 0.861 & \textbf{0.598} & +0.222\\
InternVL3-38B & 0.332 & 0.891 & 0.483 & 0.463 & 0.915 & \textbf{0.615} & +0.132\\
LLaVA-OneVision-7B & 0.098 & 0.830 & 0.176 & 0.336 & 0.836 & \textbf{0.480} & +0.304\\
\midrule
\multicolumn{8}{l}{\textbf{Streaming systems}}\\
\midrule
MMDuet & 0.227 & 0.791 & 0.352 & 0.379 & 0.806 & \textbf{0.515} & +0.163\\
Flash-VStream & 0.222 & 0.797 & 0.347 & 0.428 & 0.818 & \textbf{0.562} & +0.215\\
VideoChat-Online & 0.213 & 0.794 & 0.335 & 0.386 & 0.824 & \textbf{0.525} & +0.190\\
Dispider & 0.248 & 0.830 & 0.382 & 0.381 & 0.839 & \textbf{0.524} & +0.142\\
ReKV & 0.185 & 0.764 & 0.297 & 0.332 & 0.788 & \textbf{0.467} & +0.170\\
StreamForest & 0.257 & 0.861 & 0.396 & 0.407 & 0.867 & \textbf{0.553} & +0.157\\
MMDuet2 & 0.257 & 0.839 & 0.394 & 0.386 & 0.842 & \textbf{0.529} & +0.135\\
StreamingVLM & 0.231 & 0.824 & 0.361 & 0.404 & 0.848 & \textbf{0.548} & +0.187\\
HERMES & 0.262 & 0.855 & 0.401 & 0.404 & 0.870 & \textbf{0.552} & +0.151\\
\bottomrule
\end{tabular*}
\caption{\textbf{Main results on the test set with balanced flip directions and stable answers.} Entries are Persistent Retraction $R$, Grounded Hold $H$ from Equations~\ref{eq:r} and \ref{eq:h}, and RetractF1, and $\Delta$ is the RetractF1 gain. Streaming systems run natively under the anchored protocol.}
\label{tab:main}
\end{table}

\begin{table}[t]
\centering\scriptsize
\setlength{\tabcolsep}{2.8pt}
\begin{tabular*}{\columnwidth}{@{\extracolsep{\fill}}lrrrr@{}}
\toprule
& \multicolumn{4}{c}{\textbf{Cumulative additions}}\\
\cmidrule(l){2-5}
Configuration & Base & +PACT & +$v^\ast$ & \textbf{+Lifecycle}\\
\midrule
\multicolumn{5}{l}{\textbf{Backbone configurations}}\\
\midrule
Qwen2-VL-2B & 0.276 & 0.535 & 0.537 & \textbf{0.554}\\
Qwen2-VL-7B & 0.323 & 0.520 & 0.561 & \textbf{0.577}\\
Qwen2.5-VL-3B & 0.411 & 0.500 & 0.541 & \textbf{0.598}\\
Qwen2.5-VL-7B & 0.486 & 0.580 & 0.629 & \textbf{0.653}\\
Qwen2.5-VL-32B & 0.551 & 0.591 & 0.633 & \textbf{0.673}\\
Qwen2.5-VL-72B & 0.578 & 0.677 & 0.696 & \textbf{0.716}\\
InternVL3-1B & 0.334 & 0.413 & 0.482 & \textbf{0.492}\\
InternVL3-2B & 0.421 & 0.510 & 0.542 & \textbf{0.572}\\
InternVL3-8B & 0.448 & 0.517 & 0.559 & \textbf{0.584}\\
InternVL3-14B & 0.376 & 0.503 & 0.574 & \textbf{0.598}\\
InternVL3-38B & 0.483 & 0.568 & 0.580 & \textbf{0.615}\\
LLaVA-OneVision-7B & 0.176 & 0.338 & 0.462 & \textbf{0.480}\\
\midrule
\multicolumn{5}{l}{\textbf{Streaming systems}}\\
\midrule
MMDuet & 0.352 & 0.439 & 0.483 & \textbf{0.515}\\
Flash-VStream & 0.347 & 0.467 & 0.521 & \textbf{0.562}\\
VideoChat-Online & 0.335 & 0.452 & 0.496 & \textbf{0.525}\\
Dispider & 0.382 & 0.424 & 0.499 & \textbf{0.524}\\
ReKV & 0.297 & 0.402 & 0.435 & \textbf{0.467}\\
StreamForest & 0.396 & 0.481 & 0.517 & \textbf{0.553}\\
MMDuet2 & 0.394 & 0.460 & 0.502 & \textbf{0.529}\\
StreamingVLM & 0.361 & 0.482 & 0.511 & \textbf{0.548}\\
HERMES & 0.401 & 0.475 & 0.522 & \textbf{0.552}\\
\bottomrule
\end{tabular*}
\caption{\textbf{Incremental component ablation.} Components are added from left to right, and the final column is complete CLAIM. Entries are RetractF1.}
\label{tab:ablation}
\end{table}

\paragraph{M3 Claim lifecycle controller.}
The controller uses \textsc{silent} and \textsc{posted} states. A proposition begins in \textsc{silent}. When the host first emits claim $a_t$, CLAIM marks it \textsc{posted} and writes
\begin{equation}
\mathcal C_{t+1}=\mathcal C_t\cup\{(a_t,t,\textsc{posted})\}.
\label{eq:claim-post}
\end{equation}
This write leaves $\mathcal E_t$ unchanged, so the answer is preserved only as a claim. A posted claim remains standing until evidence justifies revision. Let $\bar a_t$ be its binary alternative, let $z_t$ be the logits after PACT and the executor, and let $\delta_{\rm rev}$ be the revision threshold. CLAIM uses margin
\begin{equation}
\gamma_t(a_t)=z_t(\bar a_t)-z_t(a_t).
\label{eq:claim-margin}
\end{equation}
The controller retains $a_t$ while $\gamma_t(a_t)<\delta_{\rm rev}$, and otherwise it emits $\bar a_t$ and records it as the revised standing claim, on which the same margin test continues, so later evidence may support another revision while the threshold guards the revised claim against unsupported relapse. The controller therefore separates the decision to revise a claim from the persistence of the revised claim.

\section{Experiments}
\label{sec:experiments}

\paragraph{Evaluation protocol.}
All backbone configurations and streaming systems use the test set. Anchored, PACT, and PACT with $v^\ast$ are scored on raw model outputs, while complete CLAIM is scored on the lifecycle-controller output. Every main run fixes $\delta_{\rm rev}=0.50$ before test evaluation.

\paragraph{Models and implementations.}
The backbone study covers Qwen2-VL~\cite{wang2024qwen2vl}, Qwen2.5-VL~\cite{bai2025qwen25vl}, InternVL3~\cite{zhu2025internvl3}, and LLaVA-OneVision~\cite{li2024llavaov} with 12 configurations. The streaming study covers nine systems~\cite{mmduet2024,flashvstream2024,videochatonline2025,dispider2025,rekv2025,streamforest2025,mmduet2_2025,streamingvlm2025,hermes2026}. All experiments run in bfloat16 on four NVIDIA L40 GPUs of 48\,GB under Ubuntu 24.04. Main scores come from deterministic decoding, and five sampling seeds on three backbones give CLAIM a standard deviation of at most 0.012.

\subsection{Main Results on RetractBench}

\paragraph{Cross-family and cross-scale results.}
Table~\ref{tab:main} shows that CLAIM improves all 12 backbone configurations across four families by 0.122 to 0.304, with a mean gain of 0.187. The decomposition shows that most of each gain comes from persistent retraction, while grounded hold never falls under CLAIM on any backbone or streaming system, so the method does not buy retraction with unwarranted revision. The largest gains occur on configurations with weaker anchored performance, including 0.304 on LLaVA-OneVision-7B and 0.278 on Qwen2-VL-2B. It also improves Qwen2.5-VL-32B, Qwen2.5-VL-72B, and InternVL3-38B by 0.122 to 0.138, so scale does not eliminate the provenance problem. CLAIM scores increase with scale within every multi-scale family, which shows that provenance control complements rather than replaces model capability. On seven backbones, CLAIM also cuts mean stale-answer exposure from 61 to 37 seconds and raises RetractF1 from 0.28 to 0.49 when only first-tick corrections count. Per-source results agree, with CLAIM ahead in 44 of 45 source-model pairs.

\paragraph{Generalization to streaming systems.}
The nine streaming systems cover compressed visual memory, dialogue-interleaved inference, retrieval, and hierarchical memory.%
\begin{table}[t]%
\centering\scriptsize%
\setlength{\tabcolsep}{3.2pt}%
\begin{tabular}{lcccccc}%
\toprule%
Backbone & Anch. & 5 & 10 & 20 & \textbf{45} & 50\\%
\midrule%
Qwen2.5-VL-3B & 0.411 & 0.582 & 0.589 & 0.594 & \textbf{0.598} & 0.597\\%
Qwen2.5-VL-7B & 0.486 & 0.637 & 0.639 & 0.643 & \textbf{0.653} & 0.651\\%
Qwen2.5-VL-72B & 0.578 & 0.695 & 0.711 & 0.715 & \textbf{0.716} & 0.713\\%
\bottomrule%
\end{tabular}%
\caption{\textbf{Warmup-size ablation.} Entries are RetractF1, and the 45-pair setting reproduces Table~\ref{tab:main}.}%
\label{tab:warmup}%
\end{table}%
\begin{table}[t]%
\centering\scriptsize%
\setlength{\tabcolsep}{2.8pt}%
\begin{tabular}{lcccccc}%
\toprule%
Backbone & Anch. & 0.35 & 0.50 & 0.65 & 0.80 & 0.95\\%
\midrule%
Qwen2.5-VL-3B & 0.411 & 0.593 & \textbf{0.598} & 0.581 & 0.559 & 0.547\\%
Qwen2.5-VL-7B & 0.486 & 0.646 & \textbf{0.653} & 0.633 & 0.619 & 0.587\\%
Qwen2.5-VL-72B & 0.578 & 0.711 & \textbf{0.716} & 0.708 & 0.682 & 0.655\\%
\bottomrule%
\end{tabular}%
\caption{\textbf{Revision-threshold sensitivity.} Entries are RetractF1, and bold marks the fixed main setting $\delta_{\rm rev}=0.50$.}%
\label{tab:threshold}%
\end{table}%
\begin{table}[t]%
\centering\scriptsize%
\begin{tabular}{lrrr}%
\toprule%
Tokens & Re-prefill & PACT & Speedup\\%
\midrule%
512 & 79 & 23 & $3.4\times$\\%
1,024 & 153 & 24 & $6.4\times$\\%
2,048 & 308 & 24 & $12.8\times$\\%
4,096 & 646 & 26 & $24.9\times$\\%
8,192 & 1,313 & 32 & $41.0\times$\\%
\bottomrule%
\end{tabular}%
\caption{\textbf{Persistent-cache efficiency.} Median latency in milliseconds per tick on Qwen2-VL-7B. PACT reuses the cache, whereas re-prefill recomputes the full prefix.}%
\label{tab:efficiency}%
\end{table}%
\begin{figure}[t]%
\centering%
\includegraphics[width=\linewidth]{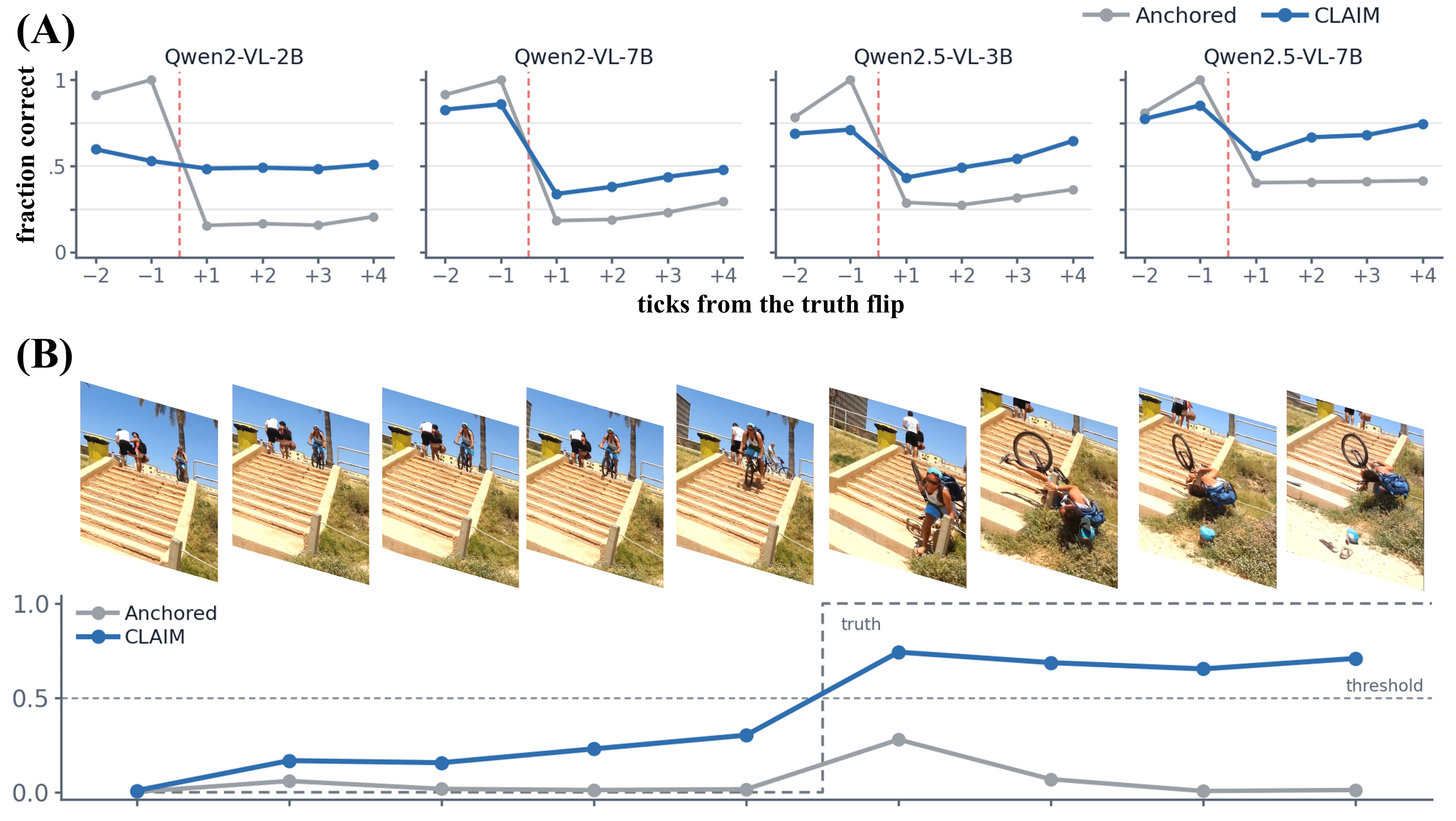}%
\caption{\textbf{Temporal correction under CLAIM.} Panel A compares correct-answer trajectories for four backbones aligned to the annotated change. Panel B traces the post-change answer probability for one RetractBench item.}%
\label{fig:temporal-correction}%
\end{figure}
CLAIM improves every system by 0.135 to 0.215 and raises final RetractF1 to 0.467--0.562. Flash-VStream gains 0.215, while HERMES gains 0.151 from the strongest native score of 0.401. Existing systems determine which observations to retain, while CLAIM controls whether self-authored claims can still support later decisions.

\subsection{Incremental Component Ablations}

\paragraph{Complementary module roles.}
Table~\ref{tab:ablation} adds modules in their operational order. PACT improves all 21 configurations by 0.040 to 0.259, which establishes provenance quarantine as a first-stage correction. Adding $v^\ast$ improves every configuration by 0.002 to 0.124, while lifecycle control contributes another 0.010 to 0.057. Their consistent progression shows that quarantine, revision execution, and persistence control address distinct residual failures, while complete CLAIM performs best on every configuration. In a matched harness, a reconsideration prompt, tuned temperature, and five-sample ensembling reach at most 0.513 on Qwen2-VL-7B, below 0.555 for PACT with $v^\ast$ on the same items.

\paragraph{Warmup size.}
Table~\ref{tab:warmup} varies only the number of paired warmup items used to estimate $v^\ast$. Five pairs already improve the three backbones by 0.117 to 0.171 over anchored inference. Performance then saturates, and 20 pairs come within 0.001 to 0.010 of the 45-pair setting. Increasing the budget to 50 changes RetractF1 by at most 0.003, and five random resamples of the 45 pairs change it by at most 0.024.

\paragraph{Revision threshold.}
Table~\ref{tab:threshold} varies the evidence margin required for revision. The fixed value of 0.50 exactly reproduces the main scores and performs best on all three backbones. A lower threshold of 0.35 remains within 0.005 to 0.007, while stricter thresholds reduce performance smoothly. The method remains above anchored inference at every threshold.

\paragraph{Persistent-cache implementation and efficiency.}
Table~\ref{tab:efficiency} compares PACT cache reuse with re-prefilling the growing context. As context length grows from 512 to 8,192 tokens, re-prefill latency rises from 79 to 1,313\,ms, while PACT rises only from 23 to 32\,ms, so the speedup widens from $3.4\times$ to $41.0\times$. Against native cached decoding, CLAIM adds 6\% to 21\% per tick up to 8,192 tokens and at most 0.14\,GB.

\subsection{Qualitative Results}

Figure~\ref{fig:temporal-correction} connects the aggregate gains to their temporal source. In Panel A, anchored correctness remains suppressed after the annotated change, whereas CLAIM raises the correct-answer rate across four backbones and preserves the gain over later ticks. In Panel B, CLAIM transfers probability from the stale answer to the post-change answer, crosses the decision threshold, and remains above it. These trajectories distinguish persistent correction from a transient switch.

\section{Conclusion}

Streaming video MLLMs must revise standing answers as evidence changes, yet their retained answers can obstruct this revision. RetractBench measures whether invalidated claims are corrected and remain corrected while stable claims are preserved across 8,005 video items. Controlled replays and causal interventions identify self-commitment anchoring, which motivates CLAIM to preserve prior claims as records while removing their evidential authority. CLAIM improves every evaluated backbone and streaming system, showing that reliable streaming reasoning requires provenance control in addition to stronger perception and memory. RetractBench and CLAIM currently cover binary questions, and open-ended answers remain future work.

\section*{Acknowledgments}
This work was supported in part by the National Key Research and Development Project under Grant 2023YFC3806000, in part by the National Natural Science Foundation of China under Grant 62676280 and 62406226, in part sponsored by Shanghai Sailing Program under Grant 24YF2748700, in part by New-Generation Information Technology under the Shanghai Key Technology R\&D Program under Grant 25511103500.

\bibliography{retractbench}

\end{document}